\documentclass[10pt,letterpaper]{article}
\usepackage[top=0.85in,left=2.75in,footskip=0.75in]{geometry}

\usepackage{amsmath,amssymb}

\usepackage{placeins}

\usepackage{changepage}

\usepackage{makecell}

\usepackage{textcomp,marvosym}

\usepackage{cite}

\usepackage{nameref,hyperref}

\usepackage[right]{lineno}

\usepackage[nopatch=eqnum]{microtype}
\DisableLigatures[f]{encoding = *, family = * }

\usepackage[table]{xcolor}

\usepackage{array}

\usepackage{booktabs}
\usepackage{tabularx}
\usepackage{array}
\usepackage{float}

\newcolumntype{+}{!{\vrule width 2pt}}

\newlength\savedwidth

\raggedright
\usepackage[aboveskip=1pt,labelfont=bf,labelsep=period,justification=raggedright,singlelinecheck=off]{caption}

\makeatletter
\renewcommand{\@biblabel}[1]{\quad#1.}
\makeatother

\usepackage{lastpage,fancyhdr,graphicx}
\usepackage{epstopdf}
\fancyheadoffset[L]{2.25in}
\fancyfootoffset[L]{2.25in}
\begin{document}
\vspace*{0.2in}

\begin{flushleft}
{\Large
\textbf\newline{Reproducibility and Model Evaluation Practices in Machine Learning Research on Building Energy Systems} 
}
\newline
\\
Gerald Schweiger\textsuperscript{1,2,3 \Yinyang},
Paul Plantosar\textsuperscript{4},
Thomas Wedenig\textsuperscript{4},
Thomas Hirsch\textsuperscript{3},
Johannes Exenberger\textsuperscript{1},
Giacomo De Gobbi\textsuperscript{4},
Christoph Schlager\textsuperscript{1},
Georg Niess\textsuperscript{4},
Michael Hadwiger\textsuperscript{1},
Tatiana Boura\textsuperscript{4},
Robert Peharz\textsuperscript{4}

\bigskip
\textbf{1} Metascience TU Wien, TU Wien, Vienna, Austria
\\
\textbf{2} Complexity Science Hub, Vienna, Austria
\\
\textbf{3} Intelligent Buildings and Systems Group, TU Wien, Vienna, Austria
\\
\textbf{4} Institute of Machine Learning and Neural Computation, TU Graz, Graz, Austria
\\

\bigskip

%
%
\Yinyang Corresponding author





gerald.schweiger@tuwien.ac.at 

\end{flushleft}
\section*{Abstract}
Machine learning (ML) is widely used in research on building energy systems, but little is known about reproducibility and model evaluation practices in this field.
Using a structured checklist, we assessed a stratified random sample of 215 journal articles published between 2017 and 2026 that applied supervised ML to building energy systems.
Only 4\% of articles openly shared their source code, 4\% shared their own data, and 2\% shared both.
None of the nine code repositories provided instructions for reproducing the reported results.
Although 59\% of articles compared the proposed method with another statistical or ML model, only 6\% included a na\"{\i}ve baseline.
Uncertainty in individual model performance was reported in 19\% of articles, uncertainty in performance differences in 1\%, and a statistical test of performance differences in 3\%.
We found little evidence of systematic differences between open-access and closed-access articles.
Journals should require authors to share data, code, and supporting documentation wherever possible and to report appropriate baseline comparisons and uncertainty estimates.

\section{Introduction}
Reproducibility is a core principle of science~\cite{hardwicke2020empirical} that can make research more efficient~\cite{munafo2017manifesto}, help to correct errors~\cite{Ioannidis2012}, and strengthen the credibility of published findings~\cite{Vazire2017}.
Yet evidence from many disciplines shows that published results often cannot be reproduced or replicated~\cite{goodman2016does,OSC2015,munafo2017manifesto,Miske2026}.
Machine learning (ML) research is no exception: data, code, or methodological details are often missing~\cite{mcdermott2021reproducibility,semmelrock2025reproducibility}, and results can vary with randomness in training and with the software and hardware used~\cite{Gundersen2022}.
In one study, more than a third of 255 ML papers could not be reproduced with independently written code~\cite{Raff2019}.
To address these problems, the ML community has introduced reproducibility checklists, code-submission policies, and reproducibility challenges~\cite{pineau2021improving,Gundersen2022}.
Transparency is also needed in model evaluation.
To judge whether a performance claim is credible, readers need to know which baselines a model was compared with, how uncertain its performance is, and, where appropriate, whether performance differences were tested statistically~\cite{kapoor2024reforms,lones2024avoiding}.
Published studies often fall short in these respects.
A review of 107 survey papers found comparisons with inadequate baselines in many areas of ML~\cite{Liao2021}.
Many papers also do not report how much their results vary~\cite{mcdermott2021reproducibility}, and in machine translation, most papers did not test performance differences statistically~\cite{Marie2021}.

The debate about rigor in ML, including reproducibility and model evaluation, began within ML research itself~\cite{Langley1988,Herrmann2024,Raff2025}.
It has since reached applied fields such as medicine~\cite{mcdermott2021reproducibility,Collins2024} and, more recently, engineering~\cite{oberascher2026assessing,mukhtar2025reproducibility}.
The present study focuses on the application of ML in building energy systems.
According to Hong and Li~\cite{hong2026good}, the field still has no consistent reporting standards comparable to those of the ML community.
To our knowledge, reproducibility practices in ML research on building energy systems have been assessed only in studies on building occupancy estimation~\cite{xu2026occupancy} and fault detection and diagnosis in HVAC systems~\cite{mukhtar2025reproducibility}.
Both assessments examined data and code availability and the reporting of evaluation metrics.
To our knowledge, no study has examined how often researchers in this field compare proposed models against naïve baselines and quantify uncertainty in model performance and performance differences.
The adoption of reproducibility guidelines and data-sharing policies raises the question of whether these practices have changed over time. 
It is also unclear whether open-access articles report methods more comprehensively or share data and code more frequently than closed-access articles.

\vspace{1em}

\subsection{Main contribution}
The main contribution of this study is an empirical assessment of reproducibility and model evaluation practices in 215 randomly sampled journal articles published between 2017 and 2026 that applied supervised ML to building energy systems.
The assessment covered the reporting of methodological and computational details, data and code availability, comparisons with naïve baselines and alternative methods, uncertainty quantification, and statistical testing of performance differences.
We also examined whether these practices varied by publication period and open-access status.
All materials, data, and code are publicly available at the following GitHub repository: \url{https://github.com/Metascience-TU-Wien/beml-transparency-reproducibility}.

\section{Background}

\subsection{Reproducibility}
Definitions of repeatability, replicability, and reproducibility vary across disciplines, particularly between computational and experimental research~\cite{plesser2018reproducibility}.
Several frameworks have been proposed to clarify these terms~\cite{goodman2016does,national2019reproducibility,gundersen2021fundamental,desai2025reproducibility}.
Gundersen~\cite{gundersen2021fundamental}, for example, distinguishes three degrees of reproducibility.
Independent investigators may obtain the same outcome, reach the same interpretation through the same analysis even if the outcome differs, or reach the same conclusion even if both the outcome and the analysis differ.
He further distinguishes four types of reproducibility according to the documentation used by independent investigators: a textual description alone or in combination with code, data, or both.
Empirical studies of reproducibility in ML commonly assess the availability of data and source code.
Reported rates vary considerably across fields and publication venues.
Between 2022 and 2024, 92--97\% of the datasets used in papers at major ML conferences (ICLR, ICML, and NeurIPS) were publicly available, and 68--80\% of these papers provided source code; in the Journal of Machine Learning Research, 55\% of papers provided source code~\cite{snelleman2026cost}.
In ML research on health published between 2017 and 2019, 55\% of papers used publicly available datasets and 20\% shared source code~\cite{mcdermott2021reproducibility}.
Lower rates of code availability have been reported in engineering.
In urban water infrastructure, 17\% of articles provided access to data and 5\% to source code ~\cite{oberascher2026assessing}.
In building energy systems, publicly available datasets were reported in 27\% of 368 studies on occupancy estimation~\cite{xu2026occupancy} and in 11\% of 65 papers on fault detection and diagnosis~\cite{mukhtar2025reproducibility}, and available source code in 10\% and 3\%, respectively.

Several studies have used checklists to assess reproducibility practices beyond data and code availability.
Direct comparisons are difficult because the studies differ in the variables they assess, the criteria they use to determine whether an item is documented, and how they aggregate the results.
Gundersen and Kjensmo~\cite{gundersen2018state} assessed 16 variables across three categories (method, data, and experiment) in 325 empirical papers from the AAAI and IJCAI conferences. The mean documentation score across the three categories was 24\%.
Dodge et al.~\cite{dodge2019show} assessed ten reporting items in 50 papers from EMNLP 2018. 
On average, papers reported 29\% of these items (our calculation from the reported item-level rates).
In engineering, Mukhtar et al.~\cite{mukhtar2025reproducibility} assessed 26 reproducibility variables in 65 conference papers on fault detection and diagnosis in HVAC systems. 
An overall score based on 17 of these variables averaged 32\%.

\subsection{Model evaluation}
How an ML model should be evaluated depends on the purpose of the research~\cite{lones2024avoiding,kapoor2024reforms}.
In ML methods research, algorithms are typically evaluated on benchmark datasets.
ML-based science uses ML models to answer scientific questions, whereas predictive analytics aims to generate accurate predictions for practical use~\cite{kapoor2024reforms}.
Several principles of model evaluation are relevant across these settings, including (i) comparisons with appropriate baselines and (ii) assessment of uncertainty in model performance and performance differences~\cite{lones2024avoiding}.
Both are addressed in the REFORMS checklist for ML-based science~\cite{kapoor2024reforms}.

(i) The use of complex models should be justified through comparisons with simpler alternatives~\cite{lones2024avoiding}.
Among the simplest baselines are na\"{\i}ve models, which generate predictions using simple rules, such as repeating the last observed value in forecasting or predicting the most frequent class in classification ~\cite{lones2024avoiding}.
For ML research on energy and buildings, recommended baselines include a na\"{\i}ve model, a traditional statistical method, and, where possible, previously published methods~\cite{hong2026good}.
In a comparison across nine forecasting datasets, Zeng et al.~\cite{zeng2023transformers} found that simply repeating the last observed value outperformed all five Transformer architectures on the exchange-rate dataset.
In building load forecasting, persistence-based forecasts outperformed long short-term memory (LSTM) networks and Transformers that were trained only on up to six months of data from the target buildings~\cite{emami2023buildingsbench,moosbrugger2026load}.
In thermal preference prediction, a majority-class baseline achieved micro-F1 scores comparable to those of trained ML models~\cite{hirsch2026replication}.
Empirical evidence on how often ML models are compared with na\"{\i}ve baselines is limited.
A review of 116 papers on wind power forecasting noted that only a small proportion reported the error of a persistence forecast~\cite{piotrowski2022evaluation}.
Of 11 studies proposing new models or implementations for exchange-rate or stock-price forecasting, only two included a na\"{\i}ve benchmark~\cite{beck2025mind}.
In educational and serious games, only three of 31 studies reporting model performance included a majority-class or chance baseline~\cite{florunda2026machine}.
Depending on the application, simpler statistical or ML models~\cite{Liao2021,hong2026good} and non-ML methods, such as physics-based models~\cite{dinatale2022physically}, can also serve as baselines.

(ii) Model performance estimates vary with the training data, evaluation data, and randomness in training~\cite{bouthillier2021accounting,kapoor2024reforms}.
This uncertainty can be quantified for the performance of an individual model and for the difference in performance between models~\cite{nadeau2003inference}.
In a reanalysis of deep reinforcement learning algorithms on the DeepMind Control Suite, most did not consistently rank above the algorithms they claimed to improve upon once variability across training runs was accounted for~\cite{agarwal2021deep}.
Empirical evidence on how often ML studies report uncertainty in model performance is limited.
Performance variability was reported in 36\% of papers in general ML, 21\% in computer vision, 29\% in natural language processing, and 41\% in healthcare~\cite{mcdermott2021reproducibility}.
Of 221 papers on medical image segmentation, 83\% claimed to outperform the state of the art, yet 55\% reported no measure of performance variability and only one reported confidence intervals~\cite{christodoulou2024confidence}.
To our knowledge, no empirical study has assessed how frequently ML studies on building energy systems quantify uncertainty in model performance or in performance differences.

Statistical tests have long been recommended for comparing ML algorithms, although the appropriate test depends on the evaluation design~\cite{dietterich1998approximate,nadeau2003inference,demsar2006statistical}.
They were reported in 20\% of deep learning studies on electroencephalography data~\cite{roy2019deep}, 35\% of empirical papers at ACL 2017~\cite{dror2018hitchhiker}, and 66\% of information retrieval papers for which significance testing was considered appropriate~\cite{sakai2016statistical}.
The use and interpretation of statistical tests in ML remain debated~\cite{demsar2008appropriateness}.
Statistical significance does not imply a practically meaningful improvement, but rather provides evidence against the null hypothesis of equal performance.
Statistical significance depends on the magnitude of the observed difference, the variability of the estimates, the sample size, and the statistical test used.
Even negligible differences may become statistically significant with sufficiently large samples, whereas practically meaningful differences may fail to reach statistical significance with smaller samples~\cite{benavoli2017time}.
Furthermore, multiple comparisons without appropriate adjustment can increase the risk of false-positive findings~\cite{demsar2006statistical}.
Bayesian approaches have been proposed to assess both the uncertainty and the practical relevance of performance differences~\cite{benavoli2017time}.
Model comparisons may account for variability arising from data sampling while overlooking other sources of variability, such as random initialization and hyperparameter optimization~\cite{bouthillier2021accounting}.
The REFORMS guidelines acknowledge that appropriate statistical tests may not always be available and recommend reporting uncertainty rather than relying on statistical tests alone~\cite{kapoor2024reforms}.

\section{Method}
\begin{figure}[htbp]
\centering
\includegraphics[width=\linewidth]{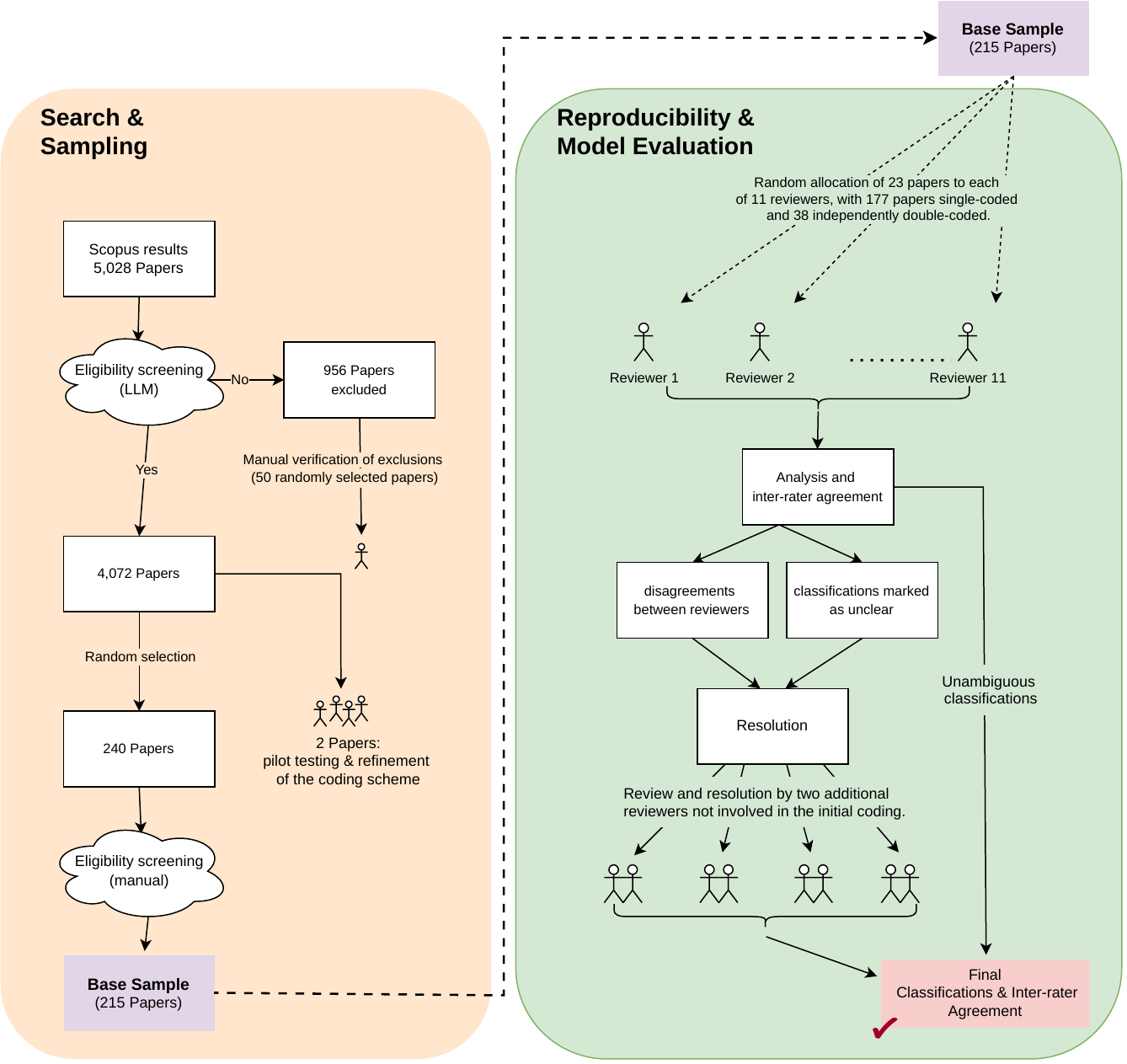}
\caption{Overview of the study design.}
\label{fig:overview}
\end{figure}

Fig~\ref{fig:overview} provides an overview of the study design, including search and sampling and the assessment of reproducibility and model evaluation.

\subsection{Search and sampling}
The study was restricted to supervised ML in building energy systems to ensure consistent assessment criteria across articles. 
Scopus was searched on 26 May 2026 using \texttt{pybliometrics} for original research articles published from 2017 through 2026. 
Titles and abstracts were screened for eligibility using an LLM (Claude Haiku 4.5), retaining articles applying supervised machine learning to building energy systems.
To check for incorrectly excluded articles, a random sample of 50 LLM-excluded articles was manually reviewed. 
Articles published between 2017 and 2026 with a known access status (open or closed) were retained for sampling.
Articles with an access status that could not be classified as open or closed were excluded from the sampling frame. 
A stratified random sample of 240 articles was then selected, with proportional allocation across five two-year publication periods and equal numbers of open-access and closed-access articles within each period.
For the analysis, the first two periods (2017--2018 and 2019--2020) were combined because they contained few articles.
After manual eligibility screening, the remaining articles were assessed using the checklist described below.
Each of 11 reviewers assessed 23 articles: 177 articles were coded by one reviewer and 38 by two reviewers to assess inter-rater agreement.
Disagreements and unclear classifications were resolved by two other reviewers who had not coded the article.

\subsection{Reproducibility and model evaluation assessment}
We developed a reproducibility and model evaluation checklist based on existing literature
(Table~\ref{tab:checklist}).
We adapted the reproducibility criteria from published frameworks and checklists for ML research \cite{gundersen2021fundamental,desai2025reproducibility,pineau2021improving}.
The reproducibility criteria covered four categories: (i) study design and characteristics, including research objectives, questions, and hypotheses, (ii) methods and evaluation, including training, validation, and testing procedures and model hyperparameters, (iii) data and preprocessing, including data origin, preprocessing steps, and data availability, and (iv) code and computational environment, including source code availability, software dependencies, and hardware specifications.
Under model evaluation, we recorded whether articles compared the proposed method with a baseline or another method, quantified uncertainty in performance, and tested performance differences statistically~\cite{kapoor2024reforms,raschka2018model,paraschakis2024confidence}.

For each article, we recorded three binary variables indicating whether the proposed method was quantitatively compared with (i) a naïve baseline, (ii) a different statistical or ML model, and (iii) a non-ML method, such as a physics-based model, rule-based logic, or a control strategy.
We distinguished between uncertainty in the performance of individual models and uncertainty in performance differences between models \cite{paraschakis2024confidence}. 
We also recorded whether authors reported a named inferential statistical test comparing the performance of different methods or variants of the same method \cite{raschka2018model}.
Detailed coding criteria and examples are provided in the accompanying repository.
The preliminary checklist was pilot-tested on two purposively selected articles. 
Each reviewer independently assessed both articles and documented questions and ambiguities encountered during coding. 
These were subsequently discussed and used to refine the checklist and coding guidelines before the main assessment.
\ifdefined\table
  \let\ChecklistEnd\relax
\else
  \documentclass[10pt,letterpaper]{article}
  \usepackage{booktabs,tabularx}
  \setlength{\textwidth}{5.25in}
  \setlength{\textheight}{8.75in}
  \setlength{\oddsidemargin}{0.625in}
  \pagestyle{empty}
  \def\ChecklistEnd{\end{document}}
\fi
\ifx\ChecklistEnd\relax\else\begin{document}\fi
\begin{table}[!htbp]
\centering
\caption{Reproducibility and model evaluation assessment checklist}
\label{tab:checklist}
\footnotesize
\setlength{\tabcolsep}{4pt}
\renewcommand{\arraystretch}{1.16}
\newcommand{\checklistgroup}[1]{%
  \multicolumn{3}{@{}l@{}}{\underline{\vphantom{g}\textit{#1}\hspace{1.5em}}}\\
  \addlinespace[2pt]}
\begin{tabularx}{\textwidth}{@{}>{\raggedright\arraybackslash}p{3.05cm}
  >{\raggedright\arraybackslash}X
  >{\raggedright\arraybackslash}p{3.4cm}@{}}
\toprule
\textbf{Item} & \textbf{Coding criterion} & \textbf{Response options} \\
\midrule
\multicolumn{3}{@{}l}{\small\textbf{A. Reproducibility}} \\
\addlinespace[2pt]
\checklistgroup{Study design and characteristics}
Author affiliation & Authors' sectoral affiliations & academia, industry, both \\
Study type & Development of new AI methods, use or comparison of existing methods, or both & methodological, application, both \\
Problem & Explicit statement of an AI-related or methodological problem, gap, or limitation & true, false \\
Objective & Explicit statement of the research objective & true, false \\
Research questions & Explicit formulation of a research question & true, false \\
Hypothesis & Explicitly labelled hypothesis, proposition, claim, or conjecture & true, false \\
\addlinespace[4pt]
\checklistgroup{Methods and evaluation}
Pseudocode or diagram & Pseudocode, algorithm diagram, or flowchart describing the method & true, false \\
Model evaluation & Description of training, validation, and testing procedures & true, false \\
Experimental setup & At least one model or experimental hyperparameter reported & true, false \\
\addlinespace[4pt]
\checklistgroup{Data and preprocessing}
Data origin & Description of data sources or acquisition, including references to another article & true, false, other paper \\
Preprocessing & Description of preprocessing or explicit statement that none was applied & true, false \\
Data availability & Availability of study data, verified where a repository link was provided & true, false, upon request, partly, link broken \\
\addlinespace[4pt]
\checklistgroup{Code and computational environment}
Source code & Availability of source code, verified where a repository link was provided & true, false, upon request, link broken \\
Software dependencies & Reporting of software or computational dependencies & true, false \\
Hardware & Hardware details sufficient to estimate the scale of computing resources required & true, false \\
\midrule
\multicolumn{3}{@{}l}{\small\textbf{B. Model evaluation}} \\
\addlinespace[2pt]
\checklistgroup{Baselines and model comparisons}
Na\"ive baseline & Simple rule without model fitting, e.g., historical mean & true, false \\
Alternative statistical or ML model & A different statistical or ML model, e.g., linear regression  & true, false \\
Non-ML method & Physics-based model, rule-based logic, or control strategy & true, false \\
\addlinespace[4pt]
\checklistgroup{Uncertainty and statistical testing}
Individual model performance & Quantified uncertainty or spread of a model's score & true, false \\
Performance difference & Quantified uncertainty of the difference in scores between methods & true, false \\
Statistical test & Named inferential test of performance differences between methods & true, false \\
\bottomrule
\end{tabularx}
\par\smallskip
\noindent\makebox[\linewidth][l]{\textit{Unclear} was a response option for every item.}
\end{table}
\ChecklistEnd

The use of LLMs during coding was restricted to locating relevant text passages, figures, and tables. All coding decisions were made by the reviewers.
During the pilot discussions, reviewers were explicitly instructed that an LLM’s failure to locate relevant information should not be interpreted as evidence that the information was absent. 
To mitigate the risk of automation bias, reviewers were instructed to manually verify such cases before classifying an item.
Code and data sharing were examined in greater detail after the checklist items were coded.
For articles sharing source code, we examined the repositories for selected research software practices \cite{wilson2017good}, including documentation, licensing, dependency specification, citation instructions, version tags, and project organization. 
For GitHub repositories, we additionally recorded repository activity and engagement metrics as of October 2026.

Results were summarized using counts, percentages, and 95\% confidence intervals, calculated using the Wilson method for individual proportions and the Newcombe method for differences in proportions.
Inter-rater agreement was assessed using the independent ratings of 38 double-coded articles before disagreements were resolved. 
For each categorical checklist item, percentage agreement and Gwet’s AC1 were calculated. AC1 was chosen because several items had highly imbalanced response categories. 

\section{Results and Discussion}
\subsection{Search and sampling}
The Scopus search identified 5,028 articles with known access status (open or closed).
LLM screening excluded 956 articles, leaving a sampling frame of 4,072 articles (46\% open access and 54\% closed access).
Manual review of 50 LLM-excluded articles confirmed that 47 (94\%; 95\% CI: 84–98\%) were correctly excluded, while three (6\%; 95\% CI: 2–16\%) were incorrectly excluded. 
Manual screening of the 240 sampled articles excluded 25, leaving 215 eligible articles (5.3\% of the sampling frame; 105 open access and 110 closed access).
Table~\ref{tab:characteristics} shows the distribution of the 215
included articles by publication period, study type, and author affiliation.
The 215 articles were published across 81 journals. 
The five most frequently represented journals were Energy and Buildings (28 articles), Energies (21), Journal of Building Engineering (19), Buildings (12), and Building and Environment (12).
\begin{table}[t]
\centering
\caption{Characteristics of the included articles.}
\label{tab:characteristics}
\small
\begin{tabular}{@{}lccc@{}}
\toprule
Characteristic & Overall & Open access & Closed access \\
\midrule
\textit{Publication period} & & & \\
\quad 2017--2020 & 15\% & 14\% & 16\% \\
\quad 2021--2022 & 20\% & 19\% & 21\% \\
\quad 2023--2024 & 31\% & 30\% & 32\% \\
\quad 2025--2026 & 33\% & 36\% & 31\% \\
\addlinespace
\textit{Study type} & & & \\
\quad Methodological & 8\% & 6\% & 11\% \\
\quad Application & 71\% & 81\% & 61\% \\
\quad Both & 21\% & 13\% & 28\% \\
\addlinespace
\textit{Author affiliation} & & & \\
\quad Academia & 81\% & 82\% & 80\% \\
\quad Industry & 1\% & 3\% & 0\% \\
\quad Academia and industry & 18\% & 15\% & 20\% \\
\bottomrule
\end{tabular}

\vspace{2mm}
\begin{minipage}{0.9\linewidth}
\footnotesize
\textit{Note.} The 2025--2026 period includes
publications identified up to the search date in 2026. Study type and author
affiliation each remained unclear for one closed-access article after
adjudication.
\end{minipage}
\end{table}

\subsection{Reproducibility and model evaluation}

Across the 4,515 assessed items, 96 (2\%) received at least one rating of unclear. 
Reviewers disagreed on 93 of the 798 double-coded items (12\%), 30 of them because one reviewer rated the item unclear. 
After review and resolution, only 4 items (0.1\%) remained unclear.
A detailed analysis of inter-rater agreement is provided in Table~\ref{tab:reliability} in the Appendix.
During pilot testing and initial coding, some checklist items proved difficult to assess.
For example, distinguishing between studies introducing methodological advances, applying existing methods, or doing both was not always straightforward. 
Similarly, assessing hardware and software dependency reporting required deciding what constituted sufficient detail. 
Disagreements also arose for seemingly straightforward items such as author affiliation. 
Comparisons with studies in other fields should be interpreted cautiously because definitions, coding criteria, and samples differ across studies.

\subsubsection{Reproducibility}

\begin{figure}[!htbp]
\centering
\includegraphics[width=0.96\linewidth]{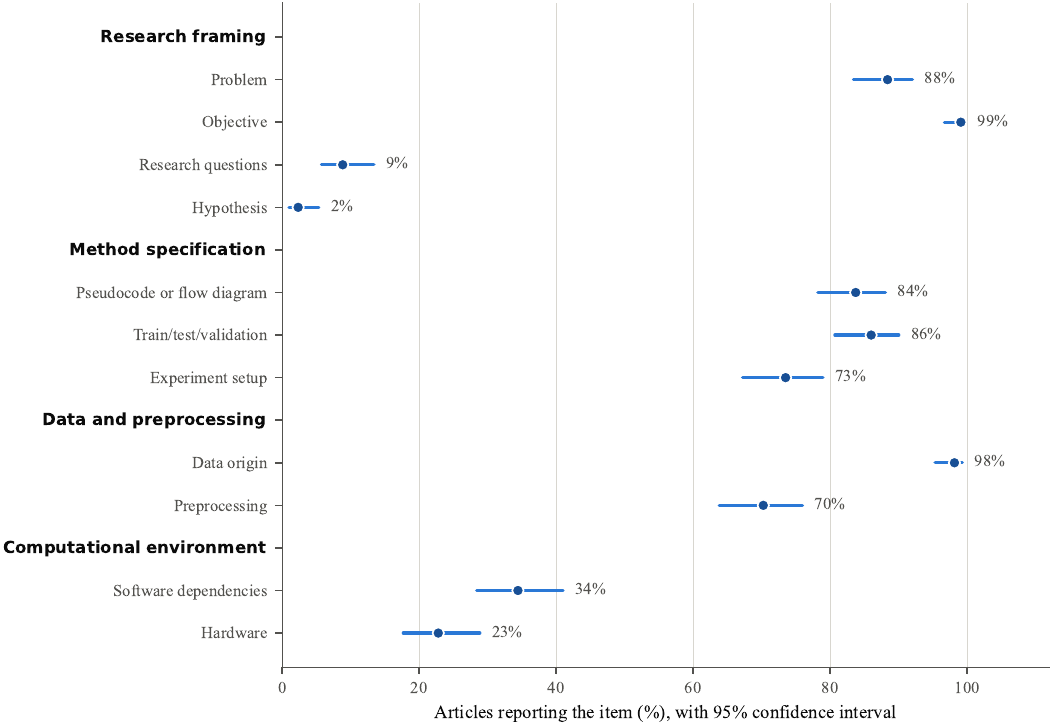}
\caption{Reporting of reproducibility checklist items}
\label{fig:reporting}
\end{figure}

\begin{figure}[!htbp]
\centering
\includegraphics[width=\linewidth]{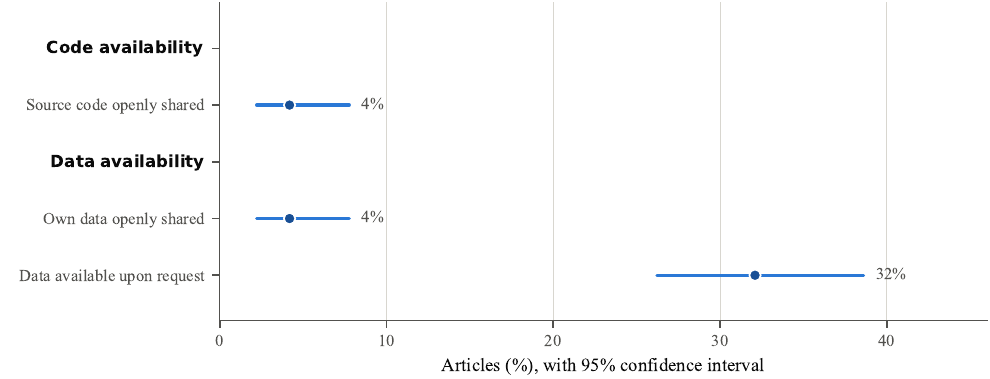}
\caption{Availability of research code and data.}
\label{fig:second_round}
\end{figure}

Reporting varied substantially across components of the research process (Fig~\ref{fig:reporting}).
Research objectives, data origin, and model evaluation procedures were commonly reported, whereas explicit research questions, hypotheses, and details of the computational environment were often absent.
The low prevalence of explicit research questions (9\%) and hypotheses (2\%) in our sample is consistent with findings from empirical papers at the AAAI and IJCAI conferences (6\% and 5\%, respectively)~\cite{gundersen2018state}.
A similar pattern was observed in a large-scale analysis of 1.3 million journal articles, in which fewer than 2\% of engineering articles explicitly mentioned research questions~\cite{thelwall2020common}.
 Of the 215 articles, nine (4\%) openly shared their source code, nine (4\%) openly shared their data, and 69 (32\%) stated that their data were available upon request (Fig~\ref{fig:second_round}).
Five articles (2\%) openly shared both code and data. 
One additional article claimed to share both, but its GitHub repository contained only data and no source code.
The rate of code sharing is close to those reported in urban water infrastructure (5\%)~\cite{oberascher2026assessing} and in fault detection and diagnosis in HVAC systems (3\%)~\cite{mukhtar2025reproducibility}, lower than in building occupancy estimation (10\%)~\cite{xu2026occupancy}, and far below the 20\% for ML research on health~\cite{mcdermott2021reproducibility}, the 55\% for the Journal of Machine Learning Research, and the 68--80\% for major ML conferences~\cite{snelleman2026cost}.

Of the nine repositories that openly share code, seven were hosted on GitHub and two on Zenodo.
Six repositories contained a README file, but only four provided instructions on how to run the code.
None of the repositories provided instructions for reproducing the results reported in the corresponding article.
Four repositories lacked a software license. 
Without a license, such code remains legally ambiguous: researchers who want to reuse it cannot tell which uses the authors permit, and so risk infringement when they copy, modify, or build on it, while the authors themselves have little control over how their work is reused \cite{morin_quick_2012}.
Of the nine repositories, six used exclusively Python (including Jupyter notebooks), one combined Python and JavaScript, one combined Python and Shell, and one used MATLAB. 
Three repositories contained only a single code file.
Five repositories provided instructions on how to cite the software when used in subsequent research, seven included a file specifying software dependencies, none contained a dedicated data or results directory, and two had version tags.
Of the seven GitHub repositories, four had fewer than ten commits. 
Three had received no stars, while the two most popular repositories had eleven stars each. 
Only one repository had been forked, receiving a single fork.
Only two repositories showed sustained development, with commits spanning more than a year from the initial upload.

Although 32\% of articles stated that data were available upon request, actual access to these data remains uncertain.
Tedersoo et al.~\cite{tedersoo2021data} obtained requested data in only 39\% of  cases across nine scientific disciplines.  
Gabelica et al.~\cite{gabelica2022many} found that only 7\% of contacted authors of articles  published in BioMed Central journals provided their data, despite  having stated that they were willing to share.
The limited documentation of shared code is consistent with findings from a survey of 588 researchers applying ML in engineering-related fields, in which insufficient documentation was the most frequently reported barrier to reusing computational artifacts and datasets \cite{schweiger2026reproducibility}.

\subsubsection{Model evaluation}
\begin{figure}[!htbp]
\centering
\includegraphics[width=\linewidth]{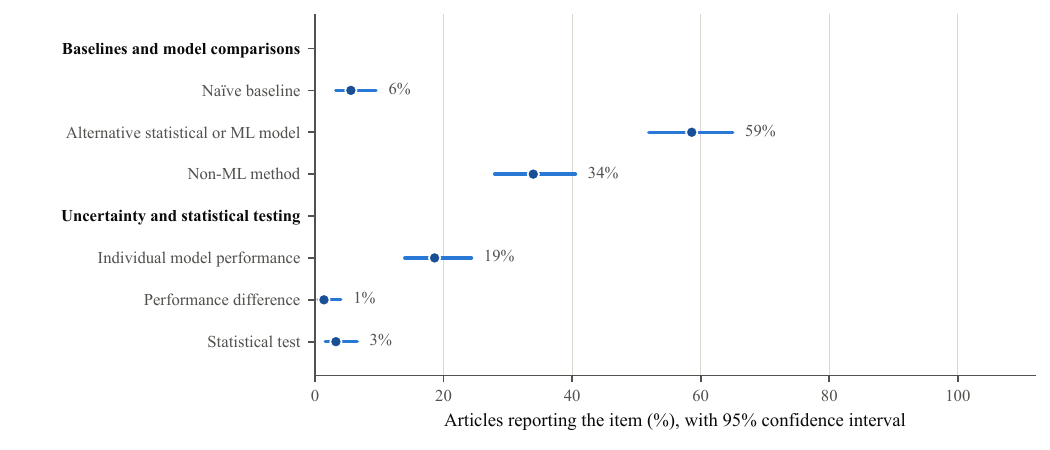}
\caption{Prevalence of model comparisons, uncertainty reporting, and statistical tests. Error bars show 95\% Wilson confidence intervals.}
\label{fig:baseline_categories}
\end{figure}

\paragraph{Baselines and model comparisons.}
Of the 215 articles, 126 (59\%) compared the proposed method with another statistical or ML model, 73 (34\%) with a non-ML method, and 12 (6\%) with a naïve baseline (Fig~\ref{fig:baseline_categories}).
Forty-four articles (20\%) reported none of these three types of comparison, and only two (1\%) reported all three (Table~\ref{tab:baseline-combinations}).

\FloatBarrier

\begin{table}[H]
\centering
\caption{Combinations of baseline comparison categories.}
\label{tab:baseline-combinations}
\small
\begin{tabular}{@{}lcc@{}}
\toprule
Combination & Articles (n) & \% \\
\midrule
Statistical or ML & 90 & 42 \\
None of the three & 44 & 20 \\
Non-ML & 43 & 20 \\
Statistical or ML + Non-ML & 26 & 12 \\
Naïve + Statistical or ML & 8 & 4 \\
Naïve + Non-ML & 2 & 1 \\
Naïve + Statistical or ML + Non-ML & 2 & 1 \\
\bottomrule
\end{tabular}
\end{table}

The limited use of na\"{\i}ve baselines in our sample (6\%) is consistent with findings from wind power forecasting, financial forecasting, and educational games~\cite{piotrowski2022evaluation,beck2025mind,florunda2026machine}.
Omitting such baselines may lead to overly optimistic conclusions about the benefits of ML~\cite{demasi2017meaningless,beck2025mind}.
Trained ML models have not consistently outperformed simple prediction rules in business and economic forecasting~\cite{Makridakis2018,makridakis2018m4}, finance~\cite{beck2025mind}, genomics~\cite{ahlmann2025deep}, chemistry~\cite{beker2022machine}, and mental health~\cite{demasi2017meaningless}.
Similar findings have been reported in building load forecasting~\cite{emami2023buildingsbench,moosbrugger2026load} and thermal preference prediction~\cite{hirsch2026replication}.
The share of articles comparing different statistical or ML models (59\%) was similar to that reported for real-time ML applications in sports (60\%)~\cite{vec2024trends}.
In urban water networks,  66\% of the reviewed studies compared at least two ML models~\cite{oberascher2026assessing}.
The share of articles reporting none of the three types of comparison (20\%) was similar to that of deep learning studies on EEG data reporting no baseline comparison (21\%)~\cite{roy2019deep}.

\paragraph{Uncertainty and statistical tests.}
Forty articles (19\%) reported uncertainty in the performance of individual models, whereas only three (1\%) reported uncertainty in performance differences between models (Fig~\ref{fig:baseline_categories}).
Seven articles (3\%) reported a named statistical test of performance differences, most frequently the Wilcoxon signed-rank test (four articles).
The share reporting uncertainty in individual model performance is just below the range reported across areas of ML research, from 21\% in computer vision to 41\% in healthcare~\cite{mcdermott2021reproducibility}.
The rare use of statistical tests is consistent with ML-based fault detection and diagnosis in HVAC systems ~\cite{mukhtar2025reproducibility}.
Rates in other areas of ML research are higher (20--66\%)~\cite{roy2019deep,dror2018hitchhiker,sakai2016statistical}, although a third of the ACL 2017 papers that reported significance did not name the test~\cite{dror2018hitchhiker} and would not meet our criterion.


\subsection{Differences by publication period and access status}

Reporting practices and artifact availability were generally similar between open-access and closed-access articles. 
The 95\% CI excluded zero for only two of 20 practices: pseudocode or diagrams were less common in open-access articles (78\% vs.\ 89\%), and all seven articles that reported a statistical test were open access.
Because we did not adjust for multiple comparisons, these two differences should be interpreted with caution.

\begin{figure}[H]
\centering
\includegraphics[width=\linewidth]{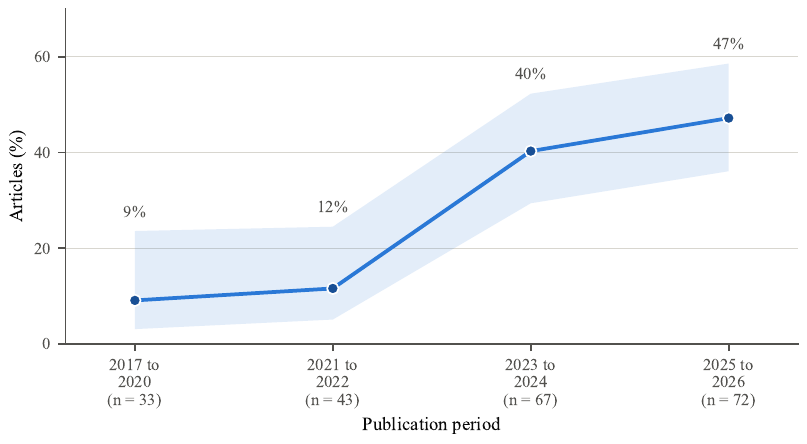}
\caption{Data availability upon request by publication period.}
\label{fig:temporal}
\end{figure}

The share of articles stating that their data were available upon request increased from 9\% in 2017–2020 to 47\% in 2025–2026 (Figure~\ref{fig:temporal}). 
In contrast, the proportion openly sharing their own data did not exceed 6\% across all publication periods.

\subsection{Limitations}
Our coding criteria were deliberately permissive. 
For example, any description of preprocessing or reporting of hyperparameters counted as positive. Consequently, the reported proportions indicate whether information was provided, not whether it was sufficiently detailed to reproduce the study.
The search strategy may have excluded relevant studies that mentioned unsupervised learning, clustering, or reinforcement learning alongside supervised methods. 
LLM screening also incorrectly excluded some relevant articles, which may have affected the composition of the sampling frame.

\section{Conclusion}
In this sample of 215 journal articles applying supervised ML to building energy systems, access to the materials needed to reproduce results was limited. 
Only 4\% of articles openly shared their data, 4\% shared their source code, and 2\% shared both. 
None of the nine code repositories provided instructions for reproducing the reported results, and four lacked a software license.
The share of articles stating that their data were available upon request increased from 9\% in 2017--2020 to 47\% in 2025--2026. 
However, previous studies have shown that such statements often do not translate into actual access to the data.
Reporting practices and artifact availability were generally similar between open-access and closed-access articles.
Although 59\% of articles compared the proposed method with another statistical or ML model, only 6\% included a naïve baseline.
Baselines are an essential safeguard against illusory progress. 
Uncertainty in individual model performance was reported in 19\% of articles, but only 1\% reported uncertainty in performance differences between models. Only 3\% of articles reported a statistical test comparing model performance.
Journals could strengthen requirements for sharing data and code, including documentation needed to reproduce computational results.
When original data cannot be shared, authors could instead provide synthetic data that preserve relevant characteristics of the original data.
Building on recommendations for standardized, machine-readable availability information \cite{cousijn2018data,hrynaszkiewicz2020developing}, journals could use short submission questionnaires to collect structured information (e.g., data and code availability) rather than relying solely on free-text statements.
Such information could also facilitate future research on automated reproducibility assessments using LLMs.

\section*{Appendix}

\begin{table}[!htbp]
\centering
\caption{Inter-rater agreement for each variable in the 38 double-coded
articles, before and after replacing ratings flagged \texttt{unclear} with
their adjudicated value.}
\label{tab:reliability}
\small
\begin{tabular}{@{}lcccccc@{}}
\toprule
 & \multicolumn{2}{c}{Raw agreement (\%)} & \multicolumn{2}{c}{AC1} & \multicolumn{2}{c}{95\% CI AC1} \\
\cmidrule(lr){2-3} \cmidrule(lr){4-5} \cmidrule(lr){6-7}
Variable & Before & After & Before & After & Before & After \\
\midrule
\multicolumn{7}{@{}l}{\textit{Reproducibility}} \\
Software dependencies & 66 & 74 & 0.56 & 0.59 & 0.34--0.78 & 0.31--0.86 \\
Experiment setup & 68 & 79 & 0.60 & 0.67 & 0.38--0.81 & 0.43--0.92 \\
Preprocessing & 74 & 76 & 0.67 & 0.61 & 0.47--0.86 & 0.34--0.87 \\
Study type & 74 & 76 & 0.68 & 0.69 & 0.50--0.87 & 0.48--0.89 \\
Data origin & 82 & 84 & 0.80 & 0.82 & 0.64--0.95 & 0.66--0.97 \\
Problem & 84 & 89 & 0.83 & 0.88 & 0.68--0.97 & 0.74--1.00 \\
Hardware & 87 & 89 & 0.83 & 0.81 & 0.67--0.98 & 0.63--1.00 \\
Author affiliation & 87 & 92 & 0.85 & 0.91 & 0.72--0.98 & 0.81--1.00 \\
Data availability & 89 & 92 & 0.88 & 0.91 & 0.76--1.00 & 0.80--1.00 \\
Train/test/validation & 89 & 95 & 0.88 & 0.94 & 0.75--1.00 & 0.85--1.00 \\
Objective & 97 & 97 & 0.97 & 0.97 & 0.92--1.00 & 0.92--1.00 \\
Pseudocode or flow diagram & 97 & 97 & 0.97 & 0.97 & 0.91--1.00 & 0.91--1.00 \\
Hypothesis & 100 & 100 & 1.00 & 1.00 & 1.00--1.00 & 1.00--1.00 \\
Research questions & 100 & 100 & 1.00 & 1.00 & 1.00--1.00 & 1.00--1.00 \\
Source code & 100 & 100 & 1.00 & 1.00 & 1.00--1.00 & 1.00--1.00 \\
\multicolumn{7}{@{}l}{\textit{Model Evaluation}} \\
Individual model performance & 84 & 87 & 0.80 & 0.79 & 0.65--0.96 & 0.59--0.99 \\
Alternative statistical or ML model & 95 & 95 & 0.90 & 0.90 & 0.76--1.00 & 0.76--1.00 \\
Non-ML method & 95 & 97 & 0.93 & 0.95 & 0.84--1.00 & 0.86--1.00 \\
Na\"ive baseline & 95 & 100 & 0.94 & 1.00 & 0.86--1.00 & 1.00--1.00 \\
Statistical test & 95 & 100 & 0.94 & 1.00 & 0.86--1.00 & 1.00--1.00 \\
Performance difference & 97 & 97 & 0.97 & 0.97 & 0.92--1.00 & 0.92--1.00 \\
\midrule
Median & 89 & 95 & 0.88 & 0.91 & & \\
\bottomrule
\end{tabular}
\end{table}

\nolinenumbers

%
%
%
\bibliography{empirical}

\end{document}